%% file: acl_main.tex
\documentclass[11pt]{article}

\usepackage[preprint]{acl}

\usepackage{times}
\usepackage{latexsym}

\usepackage[T1]{fontenc}

\usepackage[utf8]{inputenc}

\usepackage{microtype}

\usepackage{inconsolata}

\usepackage{graphicx}

\usepackage{booktabs}
\usepackage{multirow}
\usepackage{amsmath}
\usepackage{amsfonts}
\usepackage{amssymb}
\usepackage{tabularx}
\usepackage{array}
\usepackage{algorithm}
\usepackage{algpseudocode}
\usepackage[table]{xcolor}
\definecolor{highlight}{RGB}{245,240,251}

\newcolumntype{Y}{>{\raggedright\arraybackslash}X}

\newcommand{\qi}[1]{\textcolor{red}{\textbf{Qi:} #1}}

\title{Provenance-Verified Training Signals for Executable Table Reasoning}

\author{
    Qi Hao \and
    Mingyu Lu \and
    Pengyang Wang\thanks{Corresponding author.} \\
    SKL-IOTSC, University of Macau, Macao SAR, China \\
    \texttt{\{qihao,mc55412,pywang\}@um.edu.mo}
}

\begin{document}
\maketitle

\input{section/0_abstract}

\input{section/1_introduction}

\input{section/2_problem_formulation}
\input{section/3_method_hq}

\input{section/4_experiment}

\input{section/5_related_work}
\input{section/6_conclusion}
\input{section/limitation}



\bibliography{custom}

\input{section/appendix}




\end{document}

%% file: section/0_abstract.tex
\begin{abstract}
Executable program generation provides a verifiable approach to table reasoning, where models produce programs whose executions yield final answers. However, existing answer-only supervision verifies only execution outcomes and treats all answer-correct programs equally, even when they rely on different table evidence. We argue that execution correctness alone does not fully characterize a successfully verified program and introduce execution provenance as an additional source of supervision. Based on this idea, we propose \textbf{Provenance-Grounded Preference (PGP)}, a provenance-aware supervision framework that traces cell-level accesses during program execution and compares them with reference supporting evidence. PGP combines answer correctness with evidence coverage to distinguish programs that would otherwise receive identical training signals. The resulting signal can be directly incorporated into existing optimization paradigms without changing their underlying objectives. Extensive experiments on multiple executable table reasoning datasets demonstrate consistent improvements in answer accuracy and support the empirical value of execution provenance as supervision beyond answer correctness.
\end{abstract}

%% file: section/1_introduction.tex
\section{Introduction}\label{section:introduction}
Executable program generation has become the dominant paradigm for table reasoning~\cite{pasupat2015compositional,zhang2024reactable}.
Instead of directly producing natural language answers, modern systems generate executable SQL or Python/Pandas programs that explicitly represent the reasoning process and obtain answers through execution~\cite{cao2023api,zhang2024reactable}.
This paradigm provides an appealing interface between language models and symbolic computation: programs can express compositional operations over tables, their outputs can be deterministically executed, and execution results can be automatically checked against gold answers. 
These properties have also made execution correctness a natural source of supervision for optimizing reasoning models. 
Yet as executable reasoning increasingly relies on execution feedback for training, a fundamental question arises: \textit{what should count as a successfully verified program?}

\input{figure/overview}

Existing methods largely answer this question through execution outcomes: a generated program is considered successful if its execution result matches the gold answer~\cite{guu2017language,lei2025reasoningtable}.
This answer-only criterion is simple and effective, but it treats all answer-correct programs as equally valid training signals. 
In executable table reasoning, however, the same correct answer can be produced through different execution paths that rely on different table evidence. 
As illustrated in Figure~\ref{fig:overview}, Program A accesses the cells that support the answer, whereas Program B obtains the same answer from unrelated cells. Both programs produce the correct output and therefore receive the same answer-only reward, despite relying on different evidence. 
We refer to programs such as Program A as \textsc{Verified}, as they are both answer-correct and consistent with the reference evidence, and programs such as Program B as \textsc{Spurious}, as they are answer-correct but provenance-inconsistent. 
This distinction reveals a fundamental limitation of answer-only verification: it verifies what a program outputs, but not whether the program reaches that output using the appropriate evidence during program execution.

The missing piece is therefore a supervision mechanism that can distinguish answer-correct programs based on the evidence used during execution. 
Executable programs naturally provide the information needed for such supervision. Each program leaves an observable footprint over the input table during execution. 
This footprint records the cells accessed through operations such as filtering, indexing, and aggregation. We can trace these accesses and compare them with the evidence supporting the gold answer. 
This allows us to verify whether a program covers the appropriate evidence in addition to producing the correct output. 
Execution provenance therefore provides an additional dimension of supervision beyond answer correctness. It distinguishes programs that produce the same answer but rely on different evidence.

To bridge this supervision gap, we propose \textbf{Provenance-Grounded Preference (PGP)}, a provenance-aware supervision framework for executable table reasoning.
Unlike conventional answer-only supervision, PGP traces cell-level accesses during program execution and compares them with reference supporting cells. 
It combines answer correctness with evidence coverage to distinguish programs that would otherwise receive identical supervision. 
Rather than treating provenance consistency as a binary constraint, PGP uses the degree of evidence coverage to provide graded supervision among answer-correct programs. 
This preserves the supervision from execution correctness while introducing finer distinctions based on the evidence used to reach the answer.
The resulting signal can be directly incorporated into existing optimization paradigms without changing their underlying objectives. In this way, PGP provides a simple mechanism for introducing execution provenance into the training of executable reasoning models. 
Experiments across multiple datasets and optimization paradigms demonstrate the value of execution provenance as supervision beyond answer correctness.

Our contributions are summarized as follows.

\begin{itemize}
    \item  We introduce provenance verification for executable table reasoning and distinguish Verified from Spurious programs based on the evidence used during execution. This extends verification beyond answer correctness alone.
    \item   We propose Provenance-Grounded Preference (PGP), a provenance-aware supervision framework that combines answer correctness with reference-evidence coverage. The resulting signal can be incorporated into existing optimization paradigms without changing their objectives.
    \item Extensive experiments on multiple executable table reasoning datasets demonstrate the empirical value of execution provenance as an additional source of supervision beyond answer correctness.
\end{itemize}

%% file: figure/overview.tex
\begin{figure}[t]
    \centering
    \includegraphics[width=\columnwidth]{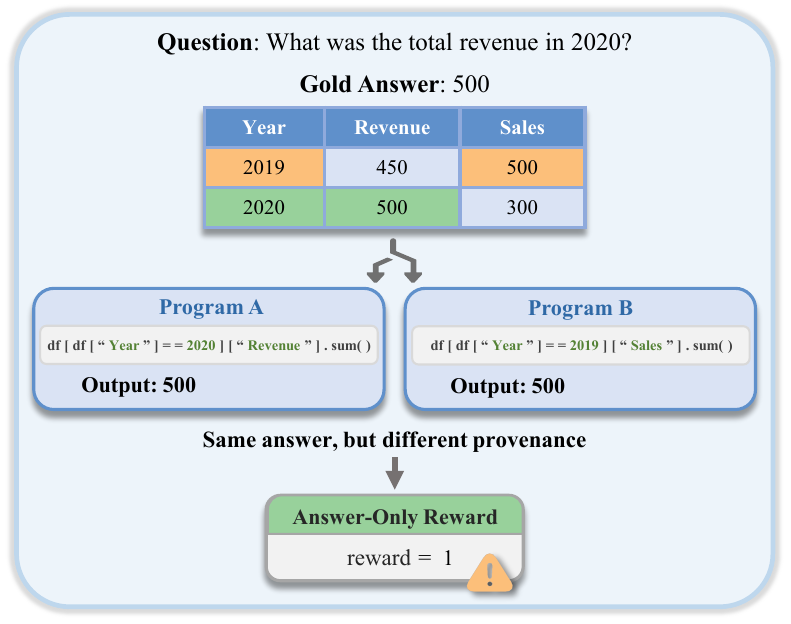}
    \caption{Answer-only verification cannot distinguish programs with different execution provenance. Both programs produce the same correct answer, but only Program A accesses the supporting evidence.}
    \label{fig:overview}
\end{figure}

%% file: section/2_problem_formulation.tex
\section{Problem Formulation}\label{section:task}
Given a table $T$, a natural language question $Q$, and the corresponding gold answer $A^{*}$, a table reasoning model $\pi_{\theta}$ generates an executable program
$p \sim \pi_{\theta}(\cdot \mid Q,T),$ whose execution produces
$\hat{A}=\operatorname{Exec}(p,T).$
Each training example is additionally associated with a gold provenance set $G$, representing the table cells that support the correct answer.

Let $\mathrm{PC}(p)$ denote whether a generated program is
provenance-consistent with the gold provenance $G$.
The label of a generated program is defined as

\begin{equation}
\operatorname{Label}(p)=
\begin{cases}
\text{\textsc{Verified}},
&
\hat{A}=A^{*},\ \mathrm{PC}(p),
\\
\text{\textsc{Spurious}},
&
\hat{A}=A^{*},\ \neg\mathrm{PC}(p),
\\
\text{\textsc{Incorrect}},
&
\hat{A}\neq A^{*}.
\end{cases}
\label{eq:program-label}
\end{equation}
A \textsc{Verified} program produces the correct answer while relying on the appropriate supporting evidence, whereas a \textsc{Spurious}
program reaches the same answer but fails the provenance-consistency criterion. 
An incorrect program fails to produce the correct answer regardless of its execution trace.
The objective is to learn a policy that generates  \textsc{Verified}
programs, which are correct in both execution outcome and supporting evidence.
Rather than treating \textsc{Spurious} and \textsc{Incorrect} Programs identically, we use provenance coverage to provide graded supervision for answer-correct programs, as described in
Section~\ref{sec:training}.

\input{figure/fig_pgp_pipeline}




%% file: figure/fig_pgp_pipeline.tex
\begin{figure*}[t]
    \centering
    \includegraphics[width=\textwidth]{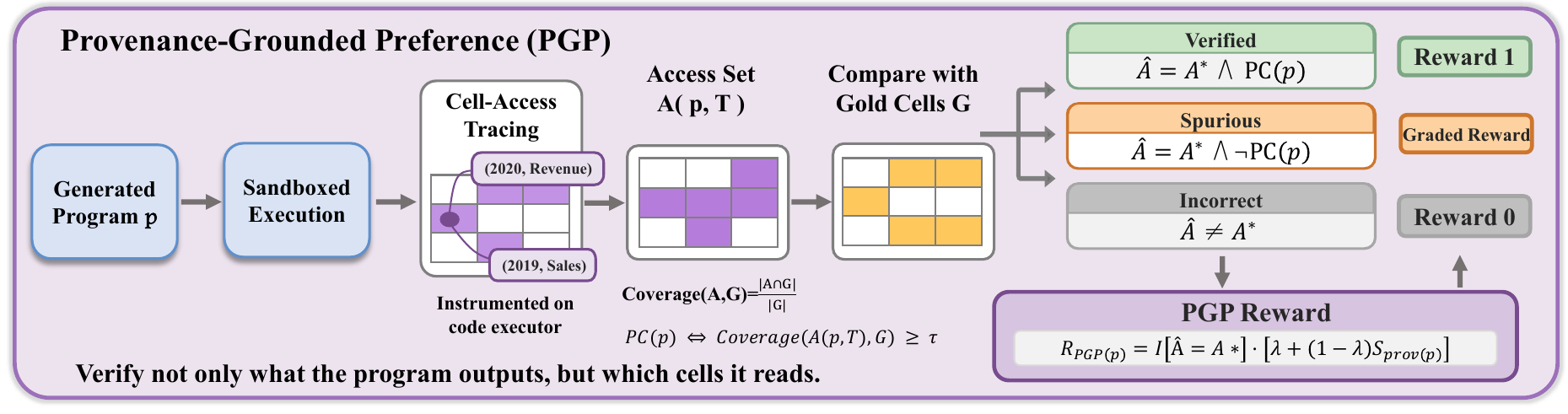}
    \caption{Overview of Provenance-Grounded Preference (PGP). PGP verifies not only whether a generated program produces the correct answer, but also whether it accesses the correct table cells.}
    \label{fig:pgp-pipeline}
\end{figure*}

%% file: section/3_method_hq.tex
\section{Method}\label{section:method}
\subsection{Overview}


We propose Provenance-Grounded Preference (PGP), a provenance-aware supervision framework for executable table reasoning. PGP augments answer correctness with information about the evidence accessed during program execution.

As shown in Figure~\ref{fig:pgp-pipeline}, PGP consists of three stages. First, an instrumented executor records the table cells accessed by each generated program. Second, PGP compares the resulting access set with the reference evidence to measure provenance coverage. Third, it combines answer correctness with provenance coverage to construct a graded supervision signal. This signal preserves answer-level supervision while distinguishing answer-correct programs according to the evidence used during execution.
The resulting signal is independent of a particular optimization objective and can be incorporated into different optimization paradigms. We describe provenance tracing and verification first, followed by its use in reward-based and preference-based optimization.

\subsection{Cell-Level Provenance Tracing}\label{section:cell-tracing}
To obtain the execution provenance of a generated program, PGP records the table cells accessed during program execution. Rather than statically analyzing the program, we instrument the execution
environment to trace table-cell accesses at runtime.
The resulting execution trace is represented as an access set $A(p,T)$, where each element is the coordinate of a table cell accessed when executing program $p$ on table $T$:
\begin{equation}
\begin{aligned}
A(p,T)
= {} & \{(i,j) \mid \text{cell } T_{ij} \text{ is accessed}\\
& \text{during the execution of } p\},
\end{aligned}
\label{eq:access-set}
\end{equation}
where $(i,j)$ denotes the row and column coordinates of a table cell.
This execution-based representation records the program's cell-level execution
provenance independent of its syntactic form.
PGP supports free-form programs within the operations covered by the instrumented executor and does not require programs to conform to a predefined domain-specific language. 
The access set is collected through runtime instrumentation, with implementation details
and supported operations provided in
Appendix~\ref{appendix:tracing}.

\subsection{Provenance Verification}\label{section:verification}
Each training example is associated with a reference provenance set $G$, represented as the coordinates of the table cells annotated as
supporting the correct answer. 
Depending on the dataset, $G$ is obtained either from annotated supporting cells or by tracing the cells referenced by gold executable programs. Dataset-specific construction details are
provided in Appendix~\ref{appendix:gold-provenance}.

Given the traced access set $A(p,T)$ and the gold provenance set $G$, we define the provenance-coverage score as
\begin{equation}
S_{\mathrm{prov}}(p) = \frac{|A(p,T)\cap G|}{|G|},
\label{eq:provenance-score}
\end{equation}
where $S_{\mathrm{prov}}(p)\in[0,1]$ measures the proportion of annotated gold evidence accessed during program execution. 
This formulation assigns the maximum score to complete coverage of $G$ without penalizing accesses to cells outside $G$.
We therefore define provenance consistency as
\begin{equation}
\begin{aligned}
\mathrm{PC}(p)
&= \mathbb{I}\!\left[S_{\mathrm{prov}}(p)\geq\tau\right] \\
&= \mathbb{I}\!\left[\frac{|A(p,T)\cap G|}{|G|}\geq\tau\right].
\end{aligned}
\label{eq:provenance-consistency}
\end{equation}
We use a coverage-based criterion rather than exact set matching because valid programs may access auxiliary cells during filtering, indexing, or aggregation.
Requiring the access set to exactly match the gold provenance set would therefore incorrectly reject programs that cover all required evidence but also access additional cells.

Combined with answer correctness, this criterion distinguishes the two types of answer-correct programs introduced in Section~\ref{section:task}. 
Programs that produce the correct answer
and satisfy Eq.~\eqref{eq:provenance-consistency} are regarded as \textsc{Verified}, whereas answer-correct programs that fail the criterion are regarded as \textsc{Spurious}. 
The thresholded criterion is used for provenance verification and evaluation, while PGP retains the continuous score $S_{\mathrm{prov}}(p)$ to provide finer supervision among answer-correct programs.

\subsection{Provenance-Grounded Supervision}\label{sec:training}
Conventional answer-only supervision assigns the same training signal to all answer-correct programs, regardless of their provenance coverage.
PGP retains answer correctness as the primary success signal and uses the provenance-coverage score defined in Eq.~\eqref{eq:provenance-score} to provide finer supervision among answer-correct programs.
Specifically, we define the unified PGP quality score as
\begin{equation}
\begin{aligned}
R_{\mathrm{PGP}}(p)
={}& \mathbb{I}\!\left[\hat{A}=A^*\right] \\
&\cdot \left[
\lambda_{\mathrm{ans}}
+
(1-\lambda_{\mathrm{ans}})S_{\mathrm{prov}}(p)
\right],
\end{aligned}
\label{eq:reward-pgp}
\end{equation}
where $\lambda_{\mathrm{ans}}\in[0,1]$ controls the base credit assigned to answer correctness. 
Under this formulation, \textsc{Incorrect} programs receive zero score, while answer-correct programs retain the base credit and receive additional credit according to their provenance coverage.
Programs with complete reference-evidence coverage receive the maximum score of one.
Programs that fail execution are treated as \textsc{Incorrect} and receive zero score.
For an answer-correct program whose provenance trace cannot be obtained, we set
$\widetilde{S}_{\mathrm{prov}}(p)=0$, assigning only the base credit for answer correctness.
This formulation treats provenance as graded supervision rather than a binary constraint, preserving answer-level supervision while providing finer distinctions among answer-correct programs.

The quality score $R_{\mathrm{PGP}}$ serves as a common supervision signal for both Group Relative Policy Optimization (GRPO) and Direct Preference Optimization (DPO).
For GRPO, we use it as a scalar reward to compute group-relative advantages.
For DPO, we use it to rank candidate programs and construct preference pairs.
In both settings, PGP modifies the supervision signal while retaining the underlying optimization objective.

\subsubsection{Reward-based Optimization}\label{section:grpo}
For reward-based optimization, we instantiate the PGP quality score as a scalar reward for Group Relative Policy Optimization (GRPO).
For each training example, GRPO samples a group of $K$ candidate programs $\{p_i\}_{i=1}^{K}$ from the current policy. 
We compute the provenance-grounded reward $R_i=R_{\mathrm{PGP}}(p_i)$ for each program and estimate its group-relative advantage as
\begin{equation}
\widehat{A}_i
=
\frac{
R_i-\operatorname{mean}(\{R_j\}_{j=1}^{K})
}{
\operatorname{std}(\{R_j\}_{j=1}^{K})+\epsilon
},
\label{eq:pgp-advantage}
\end{equation}
where $\epsilon$ is a small constant for numerical stability. 
The resulting advantages are optimized using the standard GRPO objective.

Unlike answer-only rewards, $R_{\mathrm{PGP}}$ can distinguish answer-correct programs with different provenance coverage.
This provides additional within-group supervision when such programs occur in the same sampled group.
PGP changes only the scalar reward while retaining the underlying GRPO objective.

\subsubsection{Preference-Based Optimization}
\label{section:dpo}

For preference-based optimization, we use $R_{\mathrm{PGP}}$ as a ranking score to construct
preference pairs. 
Let $x=(Q,T)$ denote a table-reasoning input.
Training proceeds for $M$ rounds, with the shared SFT checkpoint
serving as the initial policy
$\pi_{\theta_0}=\pi_{\mathrm{SFT}}$. At the beginning of round $t$, we
sample $K$ candidate programs from the policy obtained in the preceding
round:

\begin{equation}
\mathcal{C}_{t}(x)
=
\left\{
p_i
\sim
\pi_{\theta_{t-1}}(\cdot\mid x)
\right\}_{i=1}^{K}.
\label{eq:dpo-candidates}
\end{equation}

Candidates without non-empty program code are discarded. The remaining
candidates are evaluated using the unified quality score defined in
Eq.~\eqref{eq:reward-pgp}. For candidates associated with the same
input, we construct the preference dataset
\begin{equation}
\begin{aligned}
\mathcal{D}_{t}
= {} & \{
(x,p^{+},p^{-}) \mid
p^{+},p^{-}\in\mathcal{C}_{t}(x),\\
& R_{\mathrm{PGP}}(p^{+})
- R_{\mathrm{PGP}}(p^{-})
\geq\delta
\},
\end{aligned}
\label{eq:dpo-pairs}
\end{equation}
where $\delta>0$ is the minimum preference margin.

As $R_{\mathrm{PGP}}$ captures both answer correctness and
provenance coverage, the resulting data include preferences between
answer-correct and answer-incorrect programs, as well as preferences
between answer-correct programs with different provenance coverage.
This provides supervision that is unavailable under answer-only pair construction.

We optimize the resulting preference pairs using the standard DPO objective.
After each round, the updated policy $\pi_{\theta_t}$ is used to generate candidate programs for the next round.
PGP therefore changes the construction of preference supervision while retaining the underlying DPO objective.





%% file: section/4_experiment.tex
\section{Experiments}\label{section:experiments}
We conduct experiments to answer the following research questions:

    \noindent\textbf{· RQ1:} Does provenance-aware supervision improve executable table reasoning beyond answer-only supervision?
    
    \noindent\textbf{· RQ2:} How does graded provenance supervision compare with binary reward designs?
    
    \noindent\textbf{· RQ3:} How does preference-pair selection affect provenance-aware optimization?
    
    \noindent\textbf{· RQ4:} How does provenance-aware supervision affect answer-correct programs?
    
    \noindent\textbf{· RQ5:} How well does provenance-aware supervision generalize to out-of-domain datasets?

\subsection{Experimental Setup}
\label{section:experimental-setup}

\paragraph{Datasets.}
We train on a mixture of HiTab~\cite{cheng2022hitab} and WikiTableQuestions (WTQ) \cite{pasupat2015compositional} and evaluate on their held out test sets.
HiTab reference evidence is obtained by mapping annotated formulas and supporting cells to table coordinates.
WTQ reference evidence is constructed using matching rules and LLM proposals followed by human review.
Gold evidence is used for training supervision and evaluation and is excluded from generation prompts.
Dataset statistics and provenance construction details are provided in Appendix~\ref{appendix:data}.


\paragraph{Compared Methods.}
We evaluate provenance-aware supervision under two optimization paradigms: reward-based optimization~\cite{shao2024deepseekmath} and preference-based optimization~\cite{rafailov2023direct}. 
For reward-based optimization, we compare four supervision designs, including answer-only, format-oriented, and provenance-grounded rewards. 
For preference-based optimization, we compare answer-only preference construction with provenance-grounded preference construction using uniform and hard-negative pair selection. 
All variants share the same SFT initialization before iterative optimization, allowing us to isolate the effect of the subsequent supervision strategy.

We additionally compare with representative executable table-reasoning methods under the same backbone and executor, including ReAcTable \cite{zhang2024reactable}, ASTRA \citep{guo2026astra}, and ST-Raptor \citep{tang2025straptor}.

\paragraph{Evaluation Metrics.}
We report answer accuracy (\textbf{Acc}) on the full test set, together with two provenance-aware metrics: verified answer accuracy (\textbf{VAcc}) and provenance inconsistency among answer-correct predictions (\textbf{S@C}).
A program is considered verified when it produces the correct answer and its execution trace covers the gold supporting cells according to Eq.\eqref{eq:provenance-consistency}.
VAcc measures the proportion of provenance-eligible questions that are answered correctly with verified evidence coverage, while S@C measures the provenance inconsistency rate among answer-correct predictions:
\begin{equation}
\begin{aligned}
\mathrm{Acc} &=
\frac{N_{\mathrm{correct}}}{N_{\mathrm{all}}},\\
\mathrm{VAcc}&=\frac{N_{\mathrm{verified}}}{N_{\mathrm{gold}}},
\\
\mathrm{S@C}&=
\frac{N_{\mathrm{inconsistent}}}
{N_{\mathrm{verified}}+N_{\mathrm{inconsistent}}}.
\label{eq:pgp-evaluation-metrics}
\end{aligned}
\end{equation}
Here, $N_{\mathrm{correct}}$ is the number of predictions with correct final answers and $N_{\mathrm{all}}$ is the total number of test questions.
$N_{\mathrm{gold}}$ is the number of test questions with valid gold provenance, while $N_{\mathrm{verified}}$ and $N_{\mathrm{inconsistent}}$ denote the numbers of verified and provenance-inconsistent answer-correct predictions, respectively.
Detailed definitions and evaluation protocols are provided in Appendix~\ref{appendix:metrics}.



\paragraph{Implementation Details.}
We use Qwen2.5-Coder-7B-Instruct as the shared backbone for all methods. All optimization variants are initialized from the same supervised fine-tuned (SFT) program generator and use matched training settings for fair comparison. 
GRPO uses eight rollouts per question, while DPO constructs preference pairs from eight candidate programs per question. 
PGP changes only the supervision signal while retaining the underlying optimization objectives. 
Full training configurations are provided in Appendix~\ref{appendix:training-details}.

\subsection{Effect of Provenance-Aware Supervision (RQ1)}
\label{section:overall-performance}

\input{table/table_overall}
\input{figure/figure_table2}
Table~\ref{tab:main_results} compares provenance-aware supervision with the corresponding answer-only variants under reward-based and preference-based optimization.
Across both paradigms, incorporating execution provenance improves both answer accuracy and verified answer accuracy.
Under reward-based optimization, PGP improves accuracy to 71.9\% on HiTab and 66.1\% on WTQ. 
Under preference-based optimization, PGP-Hard improves accuracy to 73.7\% and 68.3\%, respectively.
The corresponding improvements in VAcc show that provenance-aware supervision also increases the number of answers with verified execution provenance.
These comparisons use the same SFT initialization and retain the underlying optimization objectives.
The consistent gains across both paradigms therefore provide evidence that execution provenance contributes useful supervision beyond answer correctness.
The provenance-aware metrics characterize how this supervision affects answer-correct programs, which we examine in Section~\ref{section:provenance-analysis}.

\subsection{Effect of Graded Provenance Supervision (RQ2)}
\label{section:optimizer-compatibility}
Figure~\ref{fig:figure_table2} examines whether provenance should be used as a binary verification constraint or as graded supervision.
Hard gating introduces provenance verification as a binary constraint, where an answer-correct program receives positive reward only when its evidence coverage reaches the verification threshold.
While this distinguishes verified programs from other candidates, it discards potentially useful distinctions among answer-correct programs with partial evidence coverage.

Graded PGP instead preserves the supervision from answer correctness and uses continuous evidence coverage to further differentiate answer-correct programs.
Graded PGP achieves the highest Acc and VAcc on both datasets.
Compared with hard gating, it increases accuracy to 71.9\% on HiTab and 66.1\% on WTQ.
These results suggest that provenance is more effective as graded supervision than as a strict binary constraint.
Rather than simply accepting or rejecting programs based on provenance, graded supervision retains partial evidence information and provides finer distinctions during optimization.

  \subsection{Effect of Preference-Pair Selection (RQ3)}
\label{section:preference-selection}
Figure~\ref{fig:table3} examines how preference-pair selection affects provenance-aware optimization. 
Both strategies use the same PGP score and DPO objective, but differ in how eligible preference pairs are selected. 
Uniform selection samples pairs without prioritizing their provenance similarity, whereas hard selection favors pairs with more similar provenance patterns but different PGP scores. 
This creates more challenging contrasts between programs that behave similarly during execution but differ in their evidence coverage.

Both selection strategies improve both Acc and VAcc over answer-only preference construction, showing that the benefit of provenance-aware supervision does not depend on a specialized pair-selection strategy.
Hard selection further improves accuracy to 73.7\% on HiTab and matches uniform selection at 68.3\% on WTQ. 
It also achieves the highest VAcc on both datasets.
These results suggest that provenance information itself provides useful preference supervision, while prioritizing more closely related provenance patterns can further refine the training signal.

\input{figure/table3}

\subsection{Provenance of Answer-Correct Programs (RQ4)}
\label{section:provenance-analysis}
Table~\ref{tab:provenance_analysis} examines how provenance-aware supervision changes the composition of answer-correct labelable programs. 
Compared with DPO-Naive, PGP-Hard increases the number of verified programs from 844 to 856 on HiTab and from 1,711 to 1,748 on WTQ. 
This consistent increase shows that provenance-aware supervision produces more predictions that satisfy both answer correctness and reference-evidence coverage during execution.

The effect on provenance-inconsistent programs differs across datasets. On HiTab, the number of inconsistent programs remains unchanged, while the increase in verified programs leads to a lower S@C. 
On WTQ, PGP-Hard both increases verified programs and reduces inconsistent programs, resulting in a lower S@C. 
Uniform selection also increases the number of verified programs on both datasets, although its effect on inconsistency is less stable. 
These results show that provenance-aware supervision primarily shifts answer-correct predictions toward stronger reference-evidence coverage, while its effect on provenance inconsistency can vary across datasets.

\input{table/table_provenance}
\input{table/table_OOD}

\subsection{Out-of-Domain Generalization (RQ5)}
\label{section:ood-generalization}

Table~\ref{tab:ood} evaluates out-of-domain generalization to AIT-QA~\citep{katsis2022aitqa} and WikiSQL~\citep{zhong2017seq2sql} after training only on HiTab and WTQ.
This setting examines whether the benefits of provenance-aware supervision extend beyond the datasets used for optimization.
On WikiSQL, PGP consistently improves answer accuracy over the corresponding answer-only baselines under both optimization paradigms.
GRPO-PGP reaches 75.4\% accuracy, while DPO-PGP-Hard achieves the highest reported accuracy of 77.6\%.
These results show that provenance-aware supervision can transfer beyond the optimization datasets.

On AIT-QA, both PGP variants outperform the shared SFT model but remain slightly below their corresponding answer-only baselines.
Overall, provenance-aware supervision shows positive transfer on WikiSQL, while its benefits are less evident on AIT-QA.
This variation suggests that the effectiveness of provenance-aware supervision depends on the target dataset.

%% file: table/table_overall.tex
\begin{table*}[t]
\centering
\small
\setlength{\tabcolsep}{11pt}
\renewcommand{\arraystretch}{1.08}
\begin{tabular}{lrrrrrr}
\toprule
& \multicolumn{3}{c}{HiTab}
& \multicolumn{3}{c}{WTQ} \\
\cmidrule(lr){2-4}
\cmidrule(lr){5-7}
Method
& Acc $\uparrow$
& VAcc $\uparrow$
& S@C $\downarrow$
& Acc $\uparrow$
& VAcc $\uparrow$
& S@C $\downarrow$ \\
\midrule
SFT
& 66.9 & 56.1 & 26.4
& 64.1 & 47.9 & 27.5 \\
\midrule
\rowcolor{highlight}
\multicolumn{7}{l}{\textit{Reward-based optimization}} \\
GRPO-Binary
& 71.3 & 60.4 & 25.9
& 65.0 & 49.1 & \textbf{26.3} \\
GRPO-Format
& 71.8 & 61.3 & 25.7
& 64.8 & 49.1 & 26.6 \\
GRPO-HardGate
& 69.6 & 58.7 & 26.0
& 64.2 & 48.2 & 27.2 \\
GRPO-PGP
& 71.9 & 61.4 & \textbf{25.6}
& 66.1 & 50.0 & 27.1 \\
\midrule
\rowcolor{highlight}
\multicolumn{7}{l}{\textit{Preference-based optimization}} \\
DPO-Naive
& 73.0 & 61.2 & 26.5
& 67.4 & 50.8 & 27.1 \\
DPO-PGP-Uniform
& 73.4 & 61.6 & 26.7
& \textbf{68.3} & 51.8 & 26.6 \\
DPO-PGP-Hard
& \textbf{73.7} & \textbf{62.1} & 26.3
& \textbf{68.3} & \textbf{51.9} & \textbf{26.3} \\
\midrule
\rowcolor{highlight}
\multicolumn{7}{l}{\textit{Table reasoning baselines}} \\
ReAcTable
& 70.3 & 59.5 & 26.0
& 64.5 & 47.6 & 27.7 \\
ASTRA
& 65.4 & 52.9 & 29.3
& 50.0 & 36.2 & 31.0 \\
ST-Raptor
& 67.4 & 55.5 & 27.9
& 55.3 & 40.1 & 29.9 \\
\bottomrule
\end{tabular}
\caption{
Performance on HiTab and WTQ. Matched comparisons within each optimization paradigm isolate the effect of provenance-aware supervision. Higher Acc and lower S@C are better.
}
\label{tab:main_results}
\end{table*}

%% file: figure/figure_table2.tex
\begin{figure*}[ht]
    \centering
    \includegraphics[width=\textwidth]{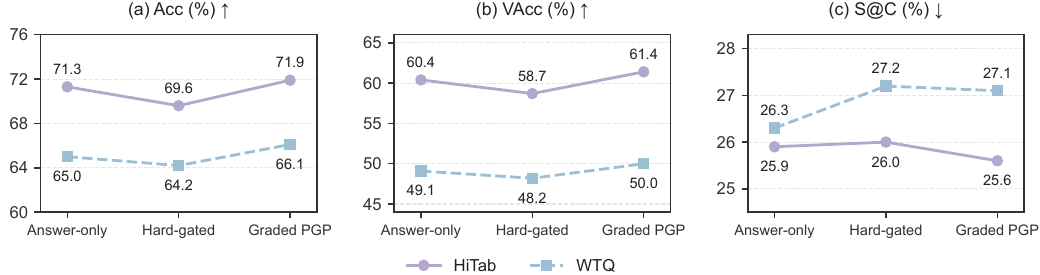}
    \caption{Comparison of answer-only, binary provenance verification, and graded provenance supervision under reward-based optimization. Graded PGP preserves answer-level supervision while using evidence coverage to distinguish answer-correct programs. Higher Acc and VAcc and lower S@C indicate better performance.}
    \label{fig:figure_table2}
\end{figure*}

%% file: figure/table3.tex
\begin{figure}[t]
    \centering
    \includegraphics[width=\columnwidth]{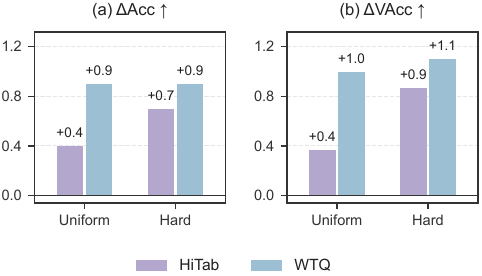}
    \caption{Effect of preference-pair selection under provenance-aware optimization. Bars show accuracy gains over answer-only preference construction.}
    \label{fig:table3}
\end{figure}

%% file: table/table_provenance.tex

\begin{table*}[t]
\centering
\small
\setlength{\tabcolsep}{6pt}
\renewcommand{\arraystretch}{1.08}
\begin{tabular}{llccccc}
\toprule
Dataset
& Method
& Labelable
& Verified
& Inconsistent
& Ambiguous
& S@C (\%) $\downarrow$ \\
\midrule

\multirow{3}{*}{HiTab}
& DPO-Naive
& 1,149 & 844 & 305 & 1 & 26.5 \\
& DPO-PGP-Uniform
& 1,158 & 849 & 309 & 0 & 26.7 \\
& DPO-PGP-Hard
& 1,161 & \textbf{856} & 305 & 0 & \textbf{26.3} \\

\midrule

\multirow{3}{*}{WTQ}
& DPO-Naive
& 2,348 & 1,711 & 637 & 89 & 27.1 \\
& DPO-PGP-Uniform
& 2,379 & 1,747 & 632 & 105 & 26.6 \\
& DPO-PGP-Hard
& 2,371 & \textbf{1,748} & 623 & 105 & \textbf{26.3} \\

\bottomrule
\end{tabular}

\caption{
Provenance composition of answer-correct DPO predictions.
Verified and Inconsistent partition the Labelable set, while Ambiguous cases are excluded.
S@C is the percentage of inconsistent programs among labelable predictions.
}
\label{tab:provenance_analysis}
\end{table*}

%% file: table/table_OOD.tex



\begin{table}[t]
\centering
\small
\setlength{\tabcolsep}{6pt}
\renewcommand{\arraystretch}{1.08}
\begin{tabular}{lcc}
\toprule
Method
& AIT-QA (Acc.)$\uparrow$
& WikiSQL (Acc.)$\uparrow$ \\
\midrule
SFT & 77.4 & 73.2 \\
\midrule
\rowcolor{highlight}
\multicolumn{3}{l}{\textit{Reward-based optimization}} \\
GRPO-Binary & 78.2 & 74.8 \\
GRPO-Format & 78.4 & 74.8 \\
GRPO-PGP & \textbf{79.1} & 75.4 \\
\midrule
\rowcolor{highlight}
\multicolumn{3}{l}{\textit{Preference-based optimization}} \\
DPO-Naive & 78.0 & 77.2 \\
DPO-PGP-Hard & 77.7 & \textbf{77.6} \\

\bottomrule
\end{tabular}
\caption{Out-of-domain answer accuracy (\%) on AIT-QA and WikiSQL after optimization on HiTab and WTQ. Bold indicates the best result within each optimization paradigm.}
\label{tab:ood}
\end{table}

%% file: section/5_related_work.tex
\section{Related Work}
\label{sec:related-work}

\subsection{Table Reasoning with Executable Programs}

Early table QA systems relied on semantic parsing to generate executable logical forms or SQL queries \citep{pasupat2015compositional}. 
Recent approaches increasingly use general-purpose programming languages, such as Python in PAL and Program-of-Thought \citep{gao2023pal,chen2023program}, as well as SQL or Python-based execution in BINDER, API-assisted reasoning, and ReAcTable \citep{cheng2023binding,cao2023api,zhang2024reactable}. 
While executable programs enable deterministic computation, answer correctness does not necessarily imply faithful reasoning, as different programs may produce the same answer using different table evidence.

\subsection{Optimization with Execution Feedback}

Execution outcomes provide automatic supervision for optimizing language models through reinforcement learning or preference optimization, including PPO, GRPO, and DPO \citep{schulman2017ppo,shao2024deepseekmath,rafailov2023direct}. 
Recent table-reasoning methods, such as Table-R1 and Reasoning-Table, leverage verifiable rewards, while Region-based Table-R1 further incorporates evidence consistency \citep{yang2025table,lei2025reasoningtable,wu2026tabler1region}. However, these signals do not necessarily verify whether generated programs access the intended supporting cells. 
Our work instead constructs provenance-grounded training signals compatible with both GRPO and DPO, without modifying their optimization objectives.

\subsection{Provenance and Faithful Reasoning}

Prior work has studied reasoning faithfulness through rationales, evidence attribution, and executable reasoning chains \citep{deyoung2020eraser,gao2023enabling,lyu2023faithful}. 
Database provenance further characterizes the input records contributing to query results \citep{buneman2001why,green2007provenance}, while weakly supervised semantic parsing identifies spurious programs that produce correct answers through unintended derivations \citep{guu2017language}. 
Building on these ideas, we trace cell-level accesses during program execution and compare them with gold evidence to distinguish Verified, Spurious, and Incorrect programs, enabling supervision based on both answer correctness and execution provenance.

%% file: section/6_conclusion.tex
\section{Conclusion}\label{section:conclusion}

In this work, we study execution provenance as an additional source of supervision for executable table reasoning.
Answer-only supervision treats all answer-correct programs equally, even when they rely on different table evidence.
To provide finer supervision, we propose \textbf{Provenance-Grounded Preference (PGP)}, which traces cell-level accesses during program execution and combines answer correctness with reference-evidence coverage.
The resulting signal distinguishes answer-correct programs according to the evidence used during execution and can be incorporated into existing optimization paradigms without changing their underlying objectives.
Experiments across multiple datasets and optimization paradigms demonstrate the empirical value of provenance-aware supervision.
Overall, our results show that verifying not only execution outcomes but also execution provenance provides useful supervision beyond answer correctness alone.

%% file: section/limitation.tex
\section*{Limitations}


PGP relies on reference evidence for provenance-aware supervision. 
Such evidence is not always directly available. 
For example, WTQ does not provide the cell-level provenance required by our executor, so we construct reference evidence separately. 
This process can involve additional annotation or manual review, and the resulting reference sets may omit alternative valid evidence. 
Runtime tracing is also limited to supported operations and may record auxiliary accesses that do not directly contribute to the final answer. 
Therefore, reference-evidence coverage should be interpreted as a measure of execution provenance rather than a complete certificate of reasoning faithfulness. 
Finally, our experiments use Qwen2.5-Coder-7B-Instruct as the shared backbone. 
Evaluation across larger models and additional model families remains an important direction for future work.

%% file: section/appendix.tex
\appendix

\section{Datasets and Gold Provenance}\label{appendix:data}

We study executable table question answering on HiTab and
WikiTableQuestions (WTQ). An example consists of a question $Q$, a table
$T$, one or more accepted answers $A^*$, and a mapped set $G$ of supporting
table cells when such evidence is available. The model receives the question
and serialized table, but neither the accepted answer nor $G$ is placed in
the generation prompt. The latter is used to construct provenance-aware
training signals and to assess answer-correct programs. The same table
serialization and cell-coordinate convention are used in training and
evaluation.

\subsection{Dataset Statistics}\label{appendix:datasets}

The frozen provenance-eligible mixed-data training pool contains
6,077 HiTab and 10,641 WTQ examples. The held-out test sets contain
1,584 HiTab and 4,344 WTQ examples, of which 1,379 and 3,371,
respectively, have nonempty mapped gold-cell sets. In the training
pool, the mean number of mapped gold cells is 1.19 for HiTab and
3.32 for WTQ; the median is one for both. These training statistics
describe the filtered provenance-eligible pool rather than the full
source datasets. Answer accuracy is evaluated on the full test sets,
whereas provenance metrics require usable gold cells.

\subsection{Gold Provenance Construction}\label{appendix:gold-provenance}

We represent the reference provenance set $G$ using zero-based cell coordinates in the serialized table.
Each coordinate identifies a data row and a column.
The header row is excluded from the data-row indexing.
The reference cells provide supporting evidence for the accepted answer and serve as the target for provenance coverage.
We use the same table serialization and coordinate convention throughout training and evaluation.

\paragraph{HiTab.} 
We obtain reference cells from existing formula references and supporting-cell annotations.
The source coordinates are mapped from the hierarchical table to its flattened representation.
Merged cells are resolved to their anchor values.
We check the mapped coordinates and cell values against the source table and record cases whose mapping cannot be verified.


\paragraph{WTQ.} 
WTQ does not provide a dedicated field for gold supporting-cell coordinates.
We therefore construct reference evidence using two LLM annotators followed by human review: \texttt{Qwen-3.7-Max} and \texttt{claude-sonnet-4}.
Each model receives the question and table together with the accepted answer and identifies the supporting cell coordinates.
The models are instructed to select direct answer evidence and operands required by the relevant table operations.
We normalize the coordinate representations and check their validity before comparing the candidate sets.
Malformed or out-of-range references are flagged for correction.

\subsection{Annotation Agreement and Human Review}
We measure agreement between the two LLM annotators before human review.
A question is counted as an agreement when the two normalized candidate cell sets are identical.
Across all WTQ questions, the agreement rate is 91.9\% with a 95\% confidence interval from 84.7\% to 96.4\%.

All examples with different candidate sets undergo human review.
We additionally review 20\% of the examples with matching candidate sets to check for errors shared by both models.
For each reviewed example an annotator examines the question and table together with the accepted answer and both candidate sets.
The annotator determines the supporting evidence and corrects missing or incorrectly selected cells.
The reviewed coordinates replace the corresponding candidates in the final reference set.
The finalized reference sets are shared across all compared models.
Examples without usable reference provenance are excluded from provenance-dependent training and evaluation.
The full test sets remain unchanged for answer-accuracy evaluation.


\section{Runtime Provenance Tracing}\label{appendix:tracing}

Each generated program is executed against its table in a restricted Python
environment with a per-program timeout. The runtime tracer records
cell-level accesses through supported table and series operations,
including indexing, filtering, aggregation, and grouping. The resulting
access set $A(p,T)$ contains coordinates observed during execution. We use
the access-tracing mode in the reported experiments. Consequently, the set
may contain intermediate or auxiliary reads in addition to cells necessary
for the final output; it should not be interpreted as a minimal causal
dependency set. Execution failures, timeouts, and incomplete traces are
recorded separately from reliable cell-access observations.

For $|G|>0$, the coverage score is
\begin{equation}
  S_{\mathrm{prov}}(p)
  =\frac{|A(p,T)\cap G|}{|G|}.
  \label{eq:appendix-coverage}
\end{equation}
We inspect the excess-access count $|A(p,T)\setminus G|$ and cell precision
$|A(p,T)\cap G|/|A(p,T)|$ alongside coverage. Full reference-cell coverage
can coexist with substantial irrelevant access, so these diagnostics are
not substitutes for Eq.~\eqref{eq:appendix-coverage}.

\section{Optimization Objectives}\label{appendix:optimization-objectives}

PGP uses answer correctness and reference-cell coverage to form a common
quality signal. The binary verification label is
$PC(p)=\mathbb{I}[S_{\mathrm{prov}}(p)\geq\tau]$, with $\tau=0.8$ and
$|G|>0$. This threshold is used to classify answer-correct programs for
evaluation; it does not binarize the graded training reward. With $C_{\mathrm{ans}}(p)=\mathbb{I}[\hat A=A^*]$, the graded reward is
\begin{equation}
\begin{aligned}
R_{\mathrm{PGP}}(p)
 &= C_{\mathrm{ans}}(p)\bigl[\lambda_{\mathrm{ans}} \\
 &\qquad + (1-\lambda_{\mathrm{ans}})S_{\mathrm{prov}}(p)\bigr],
\end{aligned}
\label{eq:appendix-pgp-reward}
\end{equation}
where $\lambda_{\mathrm{ans}}=0.25$.
The score uses raw coverage without division by $\tau$. Incorrect answers
receive zero. Programs without a reliable provenance trace are not treated
as verified positives when constructing provenance-dependent supervision.
The answer-only binary reward uses correctness alone, while the format
baseline additionally scores syntax and executability. The hard-gated
ablation, by contrast, uses correctness and the 0.8 coverage threshold to
assign a binary reward.

\subsection{GRPO Objective}

For input $x$, GRPO samples $K$ programs from the current policy and obtains
their execution-based rewards $R_1,\ldots,R_K$. It computes the
group-relative advantage
\begin{equation}
 \widehat A_i
 =\frac{R_i-\operatorname{mean}_{j}(R_j)}
        {\operatorname{std}_{j}(R_j)+\epsilon}.
\end{equation}
The clipped policy-ratio objective and reference-policy KL penalty remain
those of standard GRPO. PGP changes only the scalar reward used in the
advantage calculation. If all members of a sampled group have the same
reward, that group supplies no relative ranking signal; graded provenance
is useful when sampled answer-correct programs differ in coverage.

\subsection{DPO Objective}

DPO optimizes preference pairs $(x,p^+,p^-)$ with
\begin{equation}
\begin{aligned}
\mathcal{L}_{\mathrm{DPO}}
 &= -\log\sigma\!\left(\beta\left[r_\theta(x,p^+)
                 -r_\theta(x,p^-)\right]\right),\\
r_\theta(x,p)
 &= \log\frac{\pi_\theta(p\mid x)}
                   {\pi_{\mathrm{ref}}(p\mid x)}.
\end{aligned}
\label{eq:appendix-dpo-loss}
\end{equation}
where $\beta=0.1$. The reference policy is fixed to the initial SFT policy
throughout iterative DPO training. Answer-only pairs rank correct above
incorrect programs. PGP pairs may additionally distinguish two
answer-correct programs with different coverage. The loss function is
unchanged across pair-selection variants; only the construction of
$(p^+,p^-)$ differs.

\section{DPO Preference Construction}\label{appendix:preference-construction}

Algorithm~\ref{alg:appendix-iterative-dpo} details the three-round DPO
protocol. We begin with $\pi_{\theta_0}=\pi_{\mathrm{SFT}}$. In round $t$,
the trainable policy from round $t-1$ generates a new candidate group for
each input. Programs are executed and traced, then scored with the selected
answer-only or PGP criterion. Within-input pairs must exceed the minimum
score margin $\delta=0.1$; at most eight pairs per question are retained.
Uniform selection samples eligible pairs, whereas hard-negative selection
prioritizes small provenance-edit distance among eligible contrasts. After
the round's DPO updates, the new policy is used to generate the next
round's candidates. 

\begin{algorithm}[t]
\caption{Three-round provenance-grounded DPO}
\label{alg:appendix-iterative-dpo}
\small
\begin{algorithmic}[1]
\Require Inputs $\mathcal{X}$, SFT policy $\pi_0$, strategy $h$
\State Set fixed reference $\pi_{\mathrm{ref}}\gets\pi_0$
\For{$t=1,2,3$}
  \State $\mathcal{D}_t\gets\emptyset$
  \For{each $x\in\mathcal{X}$}
    \State Sample $K$ programs from $\pi_{t-1}$
    \State Execute, trace, and score programs
    \State Form pairs with margin $\geq\delta$
    \State Retain up to eight pairs using $h$
    \State Add retained pairs to $\mathcal{D}_t$
  \EndFor
  \State Optimize $\pi_{t-1}$ on $\mathcal{D}_t$
  \State Keep $\pi_{\mathrm{ref}}$ fixed; save $\pi_t$
\EndFor
\State \Return $\pi_3$
\end{algorithmic}
\end{algorithm}

The round-specific artifacts record the candidate-generating checkpoint,
training-question manifests, sampling parameters, reward configuration,
and pair-selection strategy. Reusing a single rollout across all rounds
would not implement this procedure: the defining feature is that
$\mathcal{C}_{t+1}$ is sampled from the updated policy $\pi_{\theta_t}$.
For within-framework comparisons, answer-only and PGP variants use the
same number of rounds, questions, candidate samples, and optimization
budget; they differ in scoring and pair selection.

\section{Implementation and Training Details}\label{appendix:training-details}

The mixed-data optimization variants initialize from a supervised
Qwen2.5-Coder-7B-Instruct program generator. Generated programs receive
the same question and serialized-table prompt format. Training uses BF16,
gradient checkpointing, and LoRA to limit memory use. We retain separate
identifiers for checkpoints, candidate rollouts, preference-pair files, and
evaluation outputs so that each reported result can be associated with
its generating policy and supervision data.

\subsection{Supervised Fine-Tuning}

Supervised fine-tuning (SFT) trains the backbone to generate
executable Python programs from questions and tables.
The resulting SFT policy initializes both GRPO and DPO.
Gold-cell coordinates are excluded from the generation prompts.
Table~\ref{tab:sft_config} summarizes the SFT configuration.

\begin{table}[t]
\centering
\small
\setlength{\tabcolsep}{30pt}
\renewcommand{\arraystretch}{1.1}
\begin{tabular}{@{}ll@{}}
\toprule
\textbf{Hyperparameter} & \textbf{Value} \\
\midrule
Max sequence length     & 3,072 \\
Training epochs         & 3 \\
Learning rate           & $2\times10^{-5}$ \\
Per-device batch size   & 1 \\
Gradient accumulation   & 32 \\
Precision               & BF16 \\
Gradient checkpointing  & Enabled \\
Random seed             & 42 \\
\bottomrule
\end{tabular}
\caption{Supervised fine-tuning configuration.}
\label{tab:sft_config}
\end{table}

\subsection{Candidate Generation}

Each DPO round samples $K=8$ completions per training input at temperature
0.8, with up to 512 generated tokens and a 2,560-token prompt limit within
the 3,072-token context. The first round samples from SFT; later rounds
sample from the DPO policy produced by the preceding round. All candidate
programs are executed under the same ten-second timeout and provenance
tracing rules. A new rollout and corresponding preference-pair file are
constructed and saved for each round. Models compared under different
pair-selection rules use matched question sets and generation budgets.

\subsection{GRPO Configuration}

GRPO uses the verl FSDP backend for actor optimization
and vLLM for rollout generation. BF16 and gradient
checkpointing are enabled to reduce memory consumption.
The PGP reward is computed from executed answers and
traced cell accesses rather than textual rationales.
Table~\ref{tab:grpo_config} summarizes the configuration.

\begin{table}[t]
\centering
\small
\renewcommand{\arraystretch}{1.1}
\begin{tabular*}{\columnwidth}{@{\extracolsep{\fill}}ll@{}}
\toprule
\textbf{Hyperparameter} & \textbf{Value} \\
\midrule
Samples per question     & 8 \\
Batch size                & 8 \\
Learning rate             & $1\times10^{-6}$ \\
Optimizer                 & AdamW \\
KL coefficient            & 0.05 \\
LoRA rank                 & 32 \\
LoRA scaling              & 64 \\
LoRA dropout              & 0.05 \\
LoRA target modules       & Linear modules \\
Precision                 & BF16 \\
Gradient checkpointing    & Enabled \\
Random seed               & 42 \\
Actor backend             & verl FSDP \\
Rollout backend           & vLLM \\
\bottomrule
\end{tabular*}
\caption{GRPO training configuration.}
\label{tab:grpo_config}
\end{table}

\subsection{DPO Configuration}

DPO runs for three rounds, starting from the shared SFT
policy with a fixed SFT reference throughout training.
Each round generates new preference pairs and continues
optimization from the preceding policy, preserving the
optimizer state and learning-rate schedule across rounds.
Candidate generation uses vLLM, while DPO optimization
uses TRL with LoRA and FSDP2 for multi-GPU training.
Table~\ref{tab:dpo_config} summarizes the configuration.

\begin{table}[t]
\centering
\small
\renewcommand{\arraystretch}{1.1}
\begin{tabular*}{\columnwidth}{@{\extracolsep{\fill}}ll@{}}
\toprule
\textbf{Hyperparameter} & \textbf{Value} \\
\midrule
Training rounds           & 3 \\
Candidates per question   & 8 \\
Preference margin         & 0.1 \\
Max pairs per question    & 8 \\
DPO $\beta$               & 0.1 \\
Learning rate             & $5\times10^{-7}$ \\
Per-device batch size     & 2 \\
Gradient accumulation     & 2 \\
Max sequence length       & 3,072 \\
LoRA rank                 & 32 \\
LoRA scaling              & 64 \\
LoRA dropout              & 0.05 \\
LoRA target modules       & Linear modules \\
Precision                 & BF16 \\
Random seed               & 42 \\
Candidate generation      & vLLM \\
Optimization backend      & TRL + LoRA \\
Distributed training      & FSDP2 \\
\bottomrule
\end{tabular*}
\caption{DPO training configuration.}
\label{tab:dpo_config}
\end{table}

\section{Evaluation Protocol}\label{appendix:evaluation}

We evaluate on the held-out HiTab and WTQ test sets using one greedily decoded completion per question ($k=1$, temperature $0$). Generated code is executed against the serialized table; its output is compared with the accepted answer set. Answer-correct programs are traced to obtain their cell accesses. Within each comparison, the same test examples, answer normalization, gold-cell mapping, trace mode, prompt format, and decoding settings are used. The final policy after the third DPO round is used for
the three-round DPO evaluation. Out-of-domain AIT-QA and WikiSQL results are reported as answer accuracy rather than as directly comparable human-gold provenance scores.

\subsection{Evaluation Metrics}
\label{appendix:metrics}

We evaluate answer correctness and provenance consistency using three complementary metrics: answer accuracy (Acc), verified answer accuracy (VAcc), and provenance inconsistency among answer-correct predictions (S@C).

Answer accuracy (Acc) measures answer correctness over the full test set:
\begin{equation}
\mathrm{Acc} =
\frac{N_{\mathrm{correct}}}{N_{\mathrm{all}}},
\end{equation}
where $N_{\mathrm{correct}}$ is the number of predictions with correct final answers and $N_{\mathrm{all}}$ is the total number of test questions.

For provenance-aware evaluation, a program is considered verified when it produces the correct answer and its execution trace satisfies the provenance-consistency criterion defined in Eq.~\eqref{eq:provenance-consistency}. Verified answer accuracy (VAcc) measures the proportion of provenance-eligible test questions that are answered correctly with verified evidence coverage:
\begin{equation}
\mathrm{VAcc} =
\frac{N_{\mathrm{verified}}}{N_{\mathrm{gold}}},
\end{equation}
where $N_{\mathrm{gold}}$ denotes the number of test questions with valid gold provenance and $N_{\mathrm{verified}}$ denotes the number of verified predictions.

S@C measures provenance inconsistency conditional on answer correctness. Among answer-correct predictions, we consider a prediction provenance-labelable when its execution trace is sufficiently reliable to determine whether it satisfies the provenance-consistency criterion. A provenance-labelable prediction is either verified or provenance-inconsistent. Let $N_{\mathrm{inconsistent}}$ denote the number of answer-correct predictions that fail the provenance-consistency criterion. The number of provenance-labelable, answer-correct predictions is therefore
\begin{equation}
N_{\mathrm{labelable}} =
N_{\mathrm{verified}}
+
N_{\mathrm{inconsistent}}.
\end{equation}
The inconsistency rate is defined as:
\begin{equation}
\mathrm{S@C} =
\frac{N_{\mathrm{inconsistent}}}
{N_{\mathrm{verified}}+N_{\mathrm{inconsistent}}}.
\end{equation}

VAcc and S@C use different denominators by design. VAcc is computed over the fixed provenance-eligible test set and captures joint answer correctness and provenance verification. In contrast, S@C is computed over provenance-labelable, answer-correct predictions and captures the rate of provenance inconsistency after conditioning on answer correctness. Predictions without reliable provenance traces or with ambiguous provenance labels are excluded from S@C and reported separately when applicable. This filtering does not affect Acc or VAcc, which are computed using their corresponding fixed evaluation sets.

\section{Additional Experimental Results}
Table~\ref{tab:appendix-spurious} summarizes the provenance
inconsistency statistics for DPO preference-selection variants.
\begin{table}[t]
\centering
\caption{Answer-correct provenance inconsistency.
S@C is the percentage of inconsistent programs among labelable cases.}
\label{tab:appendix-spurious}
\small
\setlength{\tabcolsep}{3.5pt}
\renewcommand{\arraystretch}{1.08}
\begin{tabular}{@{}llrr@{}}
\toprule
Dataset & DPO strategy & Labelable & S@C (\%) $\downarrow$ \\
\midrule
HiTab & Naive   & 1,149 & 26.5 \\
      & Uniform & 1,158 & 26.7 \\
      & Hard    & 1,161 & \textbf{26.3} \\
\addlinespace[2pt]
WTQ   & Naive   & 2,348 & 27.1 \\
      & Uniform & 2,379 & 26.6 \\
      & Hard    & 2,371 & \textbf{26.3} \\
\bottomrule
\end{tabular}
\end{table}
Hard-pair selection has the lowest inconsistency rate
in both datasets, but the absolute differences are modest. Different
models also have different labelable denominators, so aggregate rates
must not be read as transitions for individual examples. Coverage should
be interpreted together with excess access: a fully covered reference
set can still arise from a program that scans many non-reference cells.

\section{Qualitative Examples and Failure Analysis}
\label{appendix:qualitative}
We inspect execution traces to illustrate how provenance-aware supervision distinguishes answer-correct programs and where coverage-based verification remains limited. 
The examples examine programs with identical answers but different evidence access patterns, highlighting both the benefits and limitations of execution provenance.

On WTQ example \texttt{nu-1158}, the question asks for the person listed last among the Democrats. 
Two saved programs return the correct answer, ``Ed Perlmutter,'' although their execution traces differ. 
The reference provenance set is $G=\{(6,1),(6,3)\}$. 
One program searches column names for ``Democratic'' before selecting the last entry; its trace accesses seven cells in column 3 and covers only one reference cell. 
The other indexes the last row before selecting the relevant column; its trace accesses five cells in that row and covers both reference cells. 
This contrast shows why identical answers need not receive identical coverage scores. 
The higher-coverage program nevertheless reads three cells outside $G$, illustrating that provenance coverage does not require minimal access.

WTQ example \texttt{nu-3355} illustrates a complementary failure mode.
A program correctly returns ``D. Lawrence Gunnels'' for the clerk who started in 1961 and covers the single mapped reference cell. 
However, filtering the start-year column and selecting the clerk accesses 11 distinct cells, ten of them outside $G$. 
Complete reference coverage is therefore not a certificate of minimal evidence use. 
These cases illustrate that provenance coverage measures whether supporting evidence is reached during execution, while additional analyses are required to characterize the selectivity of evidence access.

These examples are illustrative trace analyses rather than substitutes for controlled aggregate comparisons or causal evidence of a particular training objective.